\documentclass[pdflatex,sn-mathphys-num,iicol]{sn-jnl}

\usepackage{graphicx}
\usepackage{amsmath,amssymb}
\usepackage{booktabs}
\usepackage{tabularx}
\usepackage{array}

\newcolumntype{Y}{>{\centering\arraybackslash}X}

\begin{document}

\title[Benchmarking Small Language Models for Legal RAG]{Benchmarking Small Language Models for Legal Retrieval-Augmented Generation: Structural Validity, Citation Compliance, and Inference Efficiency}

\author*[1]{\fnm{Bhavya Yajush} \sur{Awasthi}}\email{bhavya.yajush@gmail.com}
\author[2]{\fnm{Amit} \sur{Khaparde}}\email{amit.r.khaparde@dseu.ac.in}

\affil[1]{\orgdiv{Department of Computer Science \& Engineering},
  \orgname{DSEU Okhla II Campus},
  \orgaddress{\city{New Delhi}, \country{India}}}
\affil[2]{\orgdiv{Department of Computer Engineering},
  \orgname{DSEU G.B. Pant Okhla I Campus},
  \orgaddress{\city{New Delhi}, \country{India}}}

\abstract{Retrieval-augmented generation (RAG) can condition language-model responses on external evidence, but its usefulness in legal settings depends on more than fluent text generation. This study benchmarks five small language models (SLMs) in a local legal RAG pipeline using BM25 retrieval over the FIRE 2019 Artificial Intelligence for Legal Assistance (AILA) corpus and inference through llama.cpp. For each query, the system retrieves prior case documents, constructs a constrained prompt, and evaluates the generated response for structural usability, citation behaviour, and inference efficiency. Citation-grounded response rate is defined as the proportion of queries for which a structurally usable response contains at least one citation to a retrieved document; citation precision separately measures the proportion of extracted citations that refer to retrieved documents. Neither measure verifies whether a cited case substantively supports a legal claim. Qwen2.5-1.5B achieved a structural usability rate of 1.00 but a citation-grounded response rate of 0.16. Llama-3.2-1B achieved a structural usability rate of 0.92 and the highest mean end-to-end throughput (6.21 tokens/s), while Phi-3 Mini Q4 had the highest citation-grounded response rate (0.38) but the greatest mean time to first token (69.11 s). These results show that structural usability, citation behaviour, and inference efficiency are distinct properties of local SLM-based legal RAG. The study provides a controlled comparison under a shared retrieval and generation protocol and highlights the need to evaluate citation behaviour separately from fluency and latency.}


\maketitle

\section{Introduction}\label{sec:introduction}

Legal question answering requires systems to identify relevant precedent and communicate responses that can be checked against evidence. Retrieval-augmented generation (RAG) addresses part of this requirement by supplying retrieved documents to a generator, combining parametric language-model knowledge with non-parametric external evidence \cite{lewis2020rag}. However, retrieval does not guarantee that a generated answer will use the supplied documents faithfully. A response may be fluent and structurally complete while citing cases that were not retrieved, omitting relevant evidence, or presenting legal claims without adequate support. Recent empirical studies have documented the risks of unsupported or fabricated legal claims in language-model outputs, including in commercial legal research systems that incorporate retrieval-augmented generation \cite{dahl2024legal,magesh2025hallucination}.

Small language models (SLMs) are attractive for local legal RAG because they can run on consumer hardware without requiring queries and documents to be sent to a cloud-hosted model. However, reduced parameter counts and quantization may affect instruction following, context handling, and the consistency of generated citations. It is therefore insufficient to evaluate such systems only by generation speed or response readability.

This study evaluates five SLMs in a local legal RAG pipeline. The system uses BM25 retrieval over the FIRE 2019 AILA corpus, constructs prompts from the query and retrieved case excerpts, and generates answers locally using llama.cpp. The evaluation considers three dimensions: structural usability, citation behaviour, and inference efficiency.

The research questions are:

\begin{enumerate}
    \item How do locally deployed SLMs differ in structural output quality for legal RAG prompts?
    \item How reliably do generated citations refer to cases retrieved for the corresponding query?
    \item What trade-offs exist between inference latency and citation-related output measures?
\end{enumerate}

The central contribution is an evaluation protocol that treats citation behaviour as a measurable, retrieval-dependent property rather than assuming that fluent output is grounded. The study does not evaluate legal correctness or the substantive faithfulness of generated claims; it measures structural usability and the relationship between generated citations and the retrieved document set.

\section{Related Work}\label{sec:related-work}

\subsection{Legal information retrieval}

The FIRE 2019 AILA track established benchmark tasks for retrieving prior cases and statutes from Indian legal materials. It provides Supreme Court case documents, statutes, situational queries, and relevance judgments for the retrieval tasks \cite{bhattacharya2019aila}. The prior-case retrieval task is particularly relevant to this study because it requires identifying cases that address situations similar to a query. Lexical ranking methods remain useful baselines in information retrieval because they are comparatively simple, efficient, and reproducible. BM25 is a widely used probabilistic ranking function for this purpose \cite{robertson2009bm25}.
Recent legal retrieval research continues to explore
the relationship between precedent retrieval, statutory
retrieval, and legal reasoning. The IL-PCSR corpus
provides a common benchmark for prior-case and statute
retrieval in the Indian legal domain
\cite{paul2025ilpcsr}. Similarly, CLERC introduces
a large-scale dataset for legal case retrieval and
retrieval-augmented legal analysis, highlighting the
importance of evaluating both retrieval and subsequent
legal generation \cite{hou2025clerc}.

\subsection{Retrieval-augmented generation}

RAG systems combine a retriever with a generator so that responses can be conditioned on external documents \cite{lewis2020rag}. In legal applications, retrieved documents can provide a basis for evidence-linked answers, but the generator remains responsible for selecting, interpreting, and referencing that evidence. A retrieval pipeline may therefore supply relevant cases while the generator still produces incomplete or unsupported citations. Work on attributed RAG outputs further distinguishes whether a citation is associated with a response from whether the cited source genuinely supports the corresponding claim \cite{wallat2025faithfulness}. This distinction motivates the separation of citation presence, citation precision, and substantive legal correctness in the present study.Recent RAG evaluation frameworks have emphasized that
system performance should be assessed across multiple
dimensions rather than through answer generation alone.
ARES evaluates context relevance, answer faithfulness,
and answer relevance, while RAGAS provides a reference-free
framework for assessing retrieval and generation quality
\cite{saadfalcon2024ares,es2024ragas}. More recent work
has further demonstrated that citation correctness does
not necessarily imply citation faithfulness, since a
model may generate an attribution that appears compatible
with retrieved evidence without genuinely relying on
that evidence \cite{wallat2025faithfulness}.

\subsection{Small language models and local inference}

The evaluated models represent several open-weight model families spanning approximately 1--4 billion parameters. Phi-3 Mini is a 3.8-billion-parameter model designed for comparatively resource-constrained deployment \cite{phi3report2024}; Llama 3.2 includes lightweight 1B and 3B variants \cite{metaLlama32ModelCard2024}; and Qwen2.5 is a family of instruction-tuned models available in multiple parameter sizes \cite{qwen25Report2024}. SmolLM2 is a 1.7-billion-parameter model developed with a data-centric training approach \cite{smollm2Report2025}, while TinyLlama is a 1.1-billion-parameter model designed for compact deployment \cite{tinyllamaReport2024}. Quantized GGUF models and llama.cpp support local inference across CPU and GPU configurations \cite{gerganov2023llamacpp}. However, local execution introduces trade-offs among model size, context capacity, generation stability, and output quality.

\subsection{Evaluation of generated legal text}

Recent work has proposed more comprehensive approaches
to evaluating generated text. ARES distinguishes
context relevance, answer faithfulness, and answer
relevance, while RAGAS provides automated evaluation
metrics for retrieval-augmented generation
\cite{saadfalcon2024ares,es2024ragas}. In legal
applications, CLERC demonstrates the need to evaluate
whether generated analyses appropriately use retrieved
precedents \cite{hou2025clerc}. Furthermore, citation
correctness and citation faithfulness are distinct:
a cited document may be present in the retrieved context
without genuinely supporting the associated claim
\cite{wallat2025faithfulness}. Legal-domain evaluations
have also documented fabricated or unsupported
propositions in generated legal text
\cite{dahl2024legal,magesh2025hallucination}.

\section{System Overview}\label{sec:system}

\begin{figure}[htbp]
\centering
\includegraphics[width=\columnwidth]{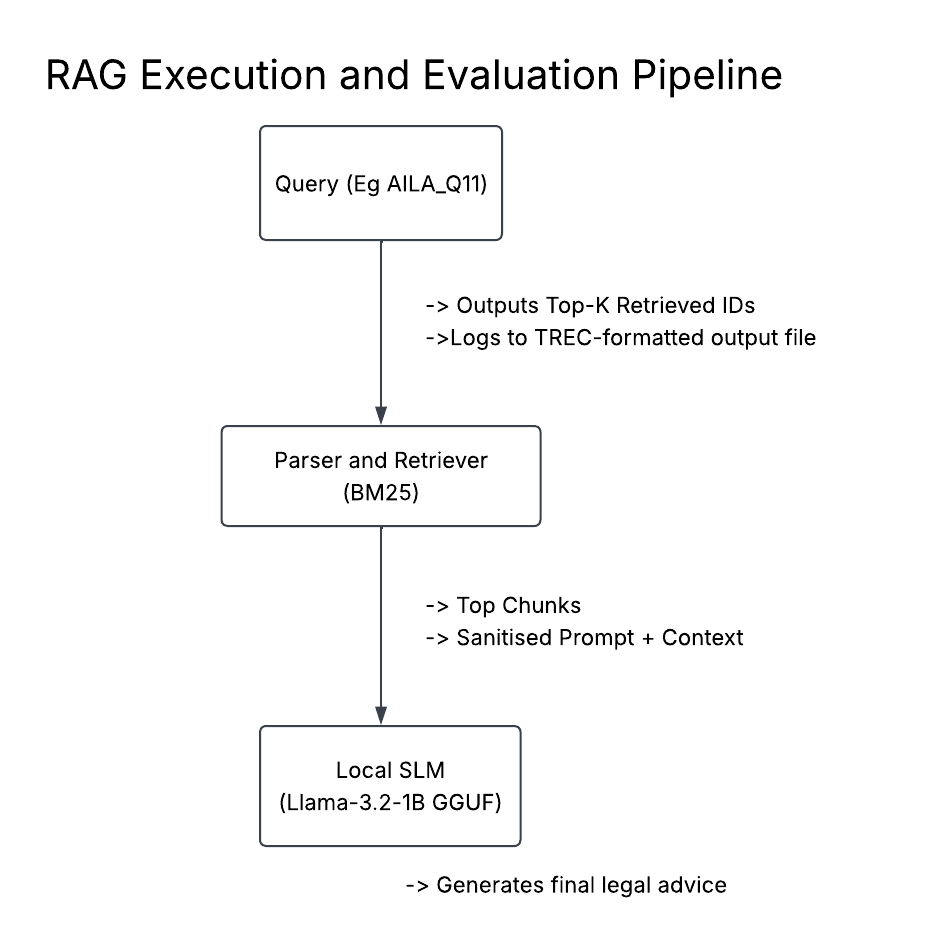}
\caption{Evaluation pipeline. BM25 retrieves prior cases for each AILA query. Retrieved excerpts are assembled into a prompt and passed to a locally executed SLM. Generated responses are evaluated for structural usability and citation behaviour against the retrieved document set.}
\label{fig:pipeline}
\end{figure}

Figure~\ref{fig:pipeline} presents the evaluation pipeline. The system processes each AILA query independently: it retrieves prior cases using BM25, selects the top \(k\) documents, truncates each case excerpt to a fixed character budget, constructs a prompt, and generates a response using a locally loaded SLM.

\subsection{Dataset}

The study uses the FIRE 2019 AILA legal-assistance benchmark. The corpus contains 197 Indian statutes, 2,914 prior-case documents, and 50 situational queries with relevance judgments \cite{bhattacharya2019aila}. The generator evaluation reported here uses all 50 queries in the experimental logs. The original AILA retrieval protocol distinguishes 10 training queries from 40 test queries; accordingly, the generation results in this study should be interpreted as a full-query-set experiment rather than as results on the official 40-query test split alone.

\subsection{Retrieval}

BM25 is used as the retriever because it is transparent, computationally lightweight, and does not require an additional embedding model or vector database. For each query, the system retrieves the top \(k=3\) prior cases. Each retrieved case is truncated to at most 1,200 characters before prompt construction. BM25 is a standard lexical ranking function and provides a reproducible baseline for document retrieval \cite{robertson2009bm25}.

Retrieval is held fixed across models. This design isolates differences in generator behaviour from differences in retrieval: all models receive the same retrieved cases for a given query.

\subsection{Prompt construction}

Each prompt contains:

\begin{itemize}
    \item A system instruction requiring the model to answer using only the supplied cases and cite the cases used.
    \item The original AILA situational query.
    \item The retrieved case excerpts, each labelled with its document identifier.
    \item An instruction to identify relevant cases and explain their relevance.
\end{itemize}

The exact prompt template is provided in the repository accompanying this manuscript. The prompt is held constant across models to support a controlled comparison.

\subsection{Local inference}

Responses are generated locally using llama.cpp with quantized GGUF model weights \cite{gerganov2023llamacpp}. The evaluation uses the following generation configuration:

\begin{itemize}
    \item Context size: 4,096 tokens.
    \item Maximum new tokens: 160.
    \item Temperature: 0.1.
    \item Top-\(p\): 0.9.
    \item Repeat penalty: 1.15.
    \item Random seed: 42.
\end{itemize}

These settings were selected to encourage stable, concise outputs. They are reported explicitly because generation parameters can materially affect output behaviour and should not be treated as model-independent.

\section{Evaluation Protocol}\label{sec:evaluation}

\subsection{Models}

The formal benchmark evaluates five SLMs:
\begin{itemize}
    \item Phi-3 Mini (3.8B parameters) \cite{phi3report2024}.
    \item Llama-3.2-1B \cite{metaLlama32ModelCard2024}.
    \item Qwen2.5-1.5B-Instruct \cite{qwen25Report2024}.
    \item SmolLM2-1.7B-Instruct \cite{smollm2Report2025}.
    \item TinyLlama-1.1B-Chat \cite{tinyllamaReport2024}.
\end{itemize}

Gemma 2B was considered during preliminary model selection but was excluded from the formal five-model benchmark. In preliminary runs, the tested quantized GGUF build exhibited substantial repetitive generation under the selected configuration. This observation is reported only to document model selection; no quantitative comparison with Gemma is made. Gemma 2 is described in its technical report as a family that includes a 2-billion-parameter variant \cite{gemma2Report2024}.

\begin{table*}[t]
\centering
\caption{Small language models included in the formal evaluation. All models were run locally using 4-bit quantized GGUF weights.}
\label{tab:models}
\small
\setlength{\tabcolsep}{4pt}
\renewcommand{\arraystretch}{1.12}
\begin{tabularx}{\textwidth}{@{}>{\centering\arraybackslash}cXcc@{}}
\toprule
Model Name & Model Filename & Parameters & Quantization \\
\midrule
Phi-3 Mini & \texttt{ phi-3-mini-4k-instruct-q4.gguf} & 3.8B & Q4 \\
Llama-3.2 1B Instruct & \texttt{ Llama-3.2-1B-Instruct-Q4\_0.gguf} & 1.0B & Q4\_0 \\
Qwen-2.5 1.5B Instruct & \texttt{ qwen2.5-1.5b-instruct-q4\_0.gguf} & 1.5B & Q4\_0 \\
SmolLM2-1.7B-Instruct & \texttt{ smollm2-1.7b-instruct-q4\_k\_m.gguf} & 1.7B & Q4\_K\_M \\
TinyLlama-1.1B-Chat-v1.0 & \texttt{ tinyllama-1.1b-chat-v1.0.Q4\_0.gguf} & 1.1B & Q4\_0 \\
\bottomrule
\end{tabularx}
\end{table*}

For reproducibility, the filenames of the GGUF files downloaded from HuggingFace have been populated in Table~\ref{tab:models} along with their parameter count and quantization level.

\subsection{Inference configuration}

All five models were evaluated using the same retrieval and generation configuration to isolate differences in generator behaviour. BM25 retrieved the top \(k=3\) prior cases for each query. Each retrieved case was truncated to at most 1,200 characters before prompt assembly. The shared configuration was:
\begin{itemize}
    \item Retrieval depth: \(k=3\).
    \item Maximum characters per retrieved case: 1,200.
    \item Context size: 4,096 tokens.
    \item Maximum newly generated tokens: 160.
    \item Temperature: 0.1.
    \item Top-\(p\): 0.9.
    \item Repeat penalty: 1.15.
    \item Random seed: 42.
    \item Generation evaluation set: all 50 AILA queries.
\end{itemize}

The fixed configuration supports comparability across models, but it may not be optimal for every model. In particular, the 160-token output limit can cause output-budget saturation, which may affect structural usability and citation behaviour. The paper therefore reports saturation separately and interprets truncated responses cautiously.

\subsection{Structural usability}

A response is considered structurally usable if it is non-empty and is not flagged by the automated detectors for degeneration or prompt echo. This operational definition measures whether the output is sufficiently coherent and distinct from the prompt to be retained for further assessment. It does not measure legal correctness, the quality of legal reasoning, or complete compliance with every semantic instruction. Reaching the generation limit is recorded separately and does not, by itself, make a response unusable.

\subsection{Citation behaviour}

For each generated response, the evaluator extracts
the cited case identifiers and compares them against
the set of documents retrieved for the corresponding
query. Citation behaviour is evaluated using
citation precision and citation-grounded response
rate.

Let $R_q$ denote the set of retrieved case
identifiers for query $q$, and let $C_{a_{m,q}}$
denote the set of case identifiers cited in the
response generated by model $m$.

Citation precision is defined as:

\begin{equation}
\mathrm{CP}(m)=
\frac{
\sum_{q\in Q}
|C_{a_{m,q}}\cap R_q|
}{
\sum_{q\in Q}|C_{a_{m,q}}|
}.
\end{equation}

Citation-grounded response rate (CGR) is defined as:

\begin{equation}
\begin{split}
\mathrm{CGR}(m) = \frac{1}{|Q|} \sum_{q \in Q} \mathbf{1}\bigl( & \mathrm{Usable}(a_m(q)) = 1 \\
& \land |C_{a_m(q)} \cap R_q| > 0 \bigr)
\end{split}
\end{equation}

Here, $\mathbf{1}[\cdot]$ is an indicator function
that returns 1 when the specified conditions are
satisfied and 0 otherwise. CGR therefore measures
the proportion of evaluated queries for which a
model produces a structurally usable response
containing at least one citation identifier that
belongs to the retrieved document set.

Citation precision measures the proportion of
generated citations that refer to retrieved
documents, whereas CGR measures the proportion of
all evaluated queries producing usable responses
with at least one retrieved-document citation.

Neither metric establishes whether a cited case
substantively supports the generated legal claim.
They measure identifier-level correspondence
between generated citations and retrieved documents,
rather than semantic citation faithfulness
\cite{wallat2025faithfulness}.

\subsection{Inference efficiency}

The pipeline records:
\begin{itemize}
    \item Prompt token count.
    \item Time to first token (TTFT).
    \item Generation time.
    \item Generated token count.
    \item Tokens per second.
    \item End-to-end response time.
\end{itemize}

Latency is reported separately from quality metrics because a model may generate quickly while producing structurally unusable or citation-poor responses. Tokens per second is calculated as generated tokens divided by total generation time; because this duration includes TTFT, the measure is an end-to-end rate rather than a decode-only rate.

\subsection{Output-budget saturation}

A response is considered to have reached the output limit when generation terminates at the configured maximum of 160 new tokens. Output-budget saturation is reported because truncation can affect both structural usability and citation behaviour. A response that is cut off before completing its answer or citation section should not be interpreted as a fully completed response.

\section{Results}\label{sec:results}

\subsection{Aggregate response and citation measures}

Table~\ref{tab:quality} reports structural usability, citation-grounded response rate, citation precision, hallucinated-citation rate, degeneration, prompt echo, and output-limit saturation. The results show that structural usability and citation behaviour are distinct dimensions. Qwen2.5-1.5B-Instruct achieved a structural usability rate of 1.00, but only 0.16 of its responses were both usable and associated with at least one retrieved case identifier. Phi-3 Mini and Llama-3.2-1B had the highest citation-grounded response rates (0.38 and 0.36, respectively), although these values do not establish claim-level legal support.

\subsection{Normalized cross-metric comparison}

\begin{figure*}[t]
\centering
\includegraphics[width=0.92\textwidth]
{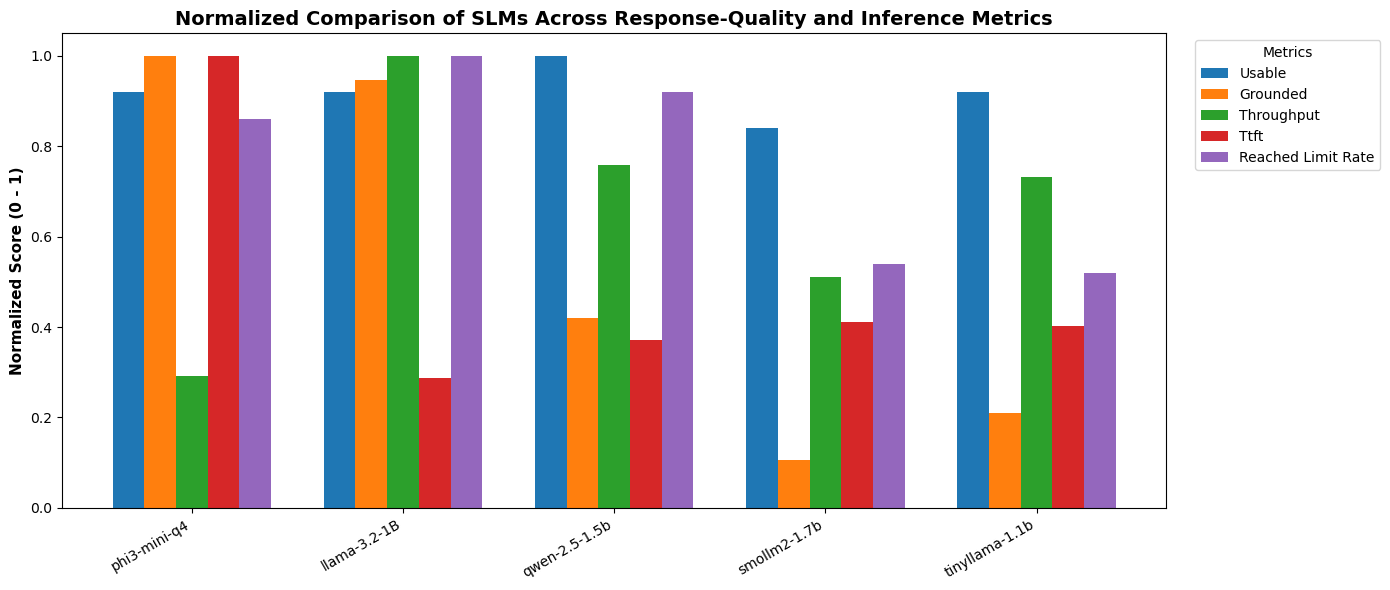}
\caption{Normalized comparison of the five evaluated SLMs across
response-quality and inference metrics. Each metric is scaled
relative to its maximum observed value. Higher values do not
uniformly indicate better performance: higher TTFT indicates
greater latency, while a higher output-limit rate indicates more
frequent generation truncation.}
\label{fig:normalized-comparison}
\end{figure*}

Figure~\ref{fig:normalized-comparison} provides a normalized comparison
of the five models across structural usability, citation-grounded
response rate, throughput, time to first token, and output-limit
saturation. The comparison highlights the differences between
response quality and inference efficiency. In particular, models
with higher structural usability do not necessarily achieve higher
citation-grounded response rates or better inference efficiency.

\begin{table*}[t]
\centering
\caption{Response-quality and citation measures over 50 query outputs per model: structural usability (\textbf{SU}), citation-grounded response rate (\textbf{CGR}), citation precision (\textbf{CP}), hallucinated-citation rate (\textbf{HCR}), degeneration rate (\textbf{DR}), prompt-echo rate (\textbf{PER}), and reached-limit rate (\textbf{RLR}). SU excludes empty, degeneration-flagged, and prompt-echo outputs without penalizing output-limit saturation. CGR is the fraction of queries with a usable answer containing at least one retrieved case identifier. CP is calculated over extracted citations. HCR is the fraction of outputs containing at least one citation identifier absent from the retrieved set.}
\label{tab:quality}
\footnotesize
\renewcommand{\arraystretch}{1.18}
\begin{tabularx}{\textwidth}{@{}l *{7}{>{\centering\arraybackslash}X}@{}}
\toprule
Model & SU & CGR & CP & HCR & DR & PER & RLR \\
\midrule
Phi-3 Mini Q4 & 0.92 & 0.38 & 1.000 & 0.00 & 0.08 & 0.00 & 0.86 \\
Llama-3.2-1B & 0.92 & 0.36 & 0.955 & 0.02 & 0.02 & 0.06 & 1.00 \\
Qwen2.5-1.5B-Instruct & 1.00 & 0.16 & 1.000 & 0.00 & 0.00 & 0.00 & 0.92 \\
SmolLM2-1.7B-Instruct & 0.84 & 0.04 & 1.000 & 0.00 & 0.00 & 0.02 & 0.54 \\
TinyLlama-1.1B-Chat & 0.92 & 0.08 & 0.778 & 0.04 & 0.00 & 0.02 & 0.52 \\
\bottomrule
\end{tabularx}
\end{table*}

SmolLM2-1.7B-Instruct had the lowest citation-grounded response rate (0.04) and returned empty responses for 14\% of queries. TinyLlama-1.1B-Chat had the lowest citation precision (0.778) and a hallucinated-citation rate of 0.04. Llama-3.2-1B reached the output limit on every query, while the other models reached the limit on between 52\% and 92\% of queries. These results indicate that the fixed output budget affected a substantial fraction of the generated responses.

\subsection{Inference efficiency}

Table~\ref{tab:efficiency} reports mean and median TTFT, mean generation time, end-to-end throughput, and token counts. Llama-3.2-1B had the lowest mean TTFT (19.85 s) and the highest mean end-to-end throughput (6.21 tokens/s). Phi-3 Mini Q4 had the highest mean TTFT (69.11 s) and the lowest throughput (1.81 tokens/s). These are machine-specific measurements and should be interpreted as comparisons under the reported experimental setup rather than as universal model rankings.

\begin{table*}[t]
\centering
\caption{Inference efficiency over 50 query outputs per model. TTFT and throughput are shown as mean (median); generation time, prompt tokens, and generated tokens are means. Throughput is end-to-end because generation time includes TTFT.}
\label{tab:efficiency}
\scriptsize
\setlength{\tabcolsep}{4pt}
\renewcommand{\arraystretch}{1.15}
\begin{tabular*}{\textwidth}{@{\extracolsep{\fill}}lccccc@{}}
\toprule
Model & \shortstack{TTFT\\(s)} & \shortstack{Generation\\time (s)} & \shortstack{Throughput\\(tokens/s)} & \shortstack{Prompt\\tokens} & \shortstack{Generated\\tokens} \\
\midrule
Phi-3 Mini Q4 & 69.11 (67.68) & 91.22 & 1.81 (1.79) & 2096.5 & 159.9 \\
Llama-3.2-1B & 19.85 (20.02) & 26.51 & 6.21 (5.99) & 1699.6 & 160.0 \\
Qwen2.5-1.5B-Instruct & 25.70 (26.14) & 34.29 & 4.71 (4.67) & 1828.1 & 157.0 \\
SmolLM2-1.7B-Instruct & 28.43 (27.64) & 35.70 & 3.17 (3.73) & 1915.9 & 113.7 \\
TinyLlama-1.1B-Chat & 27.83 (27.37) & 33.59 & 4.55 (4.55) & 2100.0 & 148.4 \\
\bottomrule
\end{tabular*}
\end{table*}

TTFT accounts for approximately 75--83\% of mean generation time across the five models, indicating that prompt processing is a substantial component of the measured latency. Prompt token counts range from approximately 1,700 to 2,100 despite the use of the same retrieved text, reflecting differences in model tokenization. Consequently, TTFT comparisons are not based on identical token counts, and the observed differences should not be attributed solely to model architecture or parameter count.

\subsection{Degenerate generation and model selection}

Gemma-2B was not included in the formal results because the quantized GGUF variant examined during preliminary testing exhibited severe repetition and did not consistently produce usable legal responses under the selected generation configuration. This was a qualitative model-selection observation rather than a controlled evaluation. The other models also produced some degenerate outputs, as reflected in the degeneration column of Table~\ref{tab:quality}. The presence of degenerate outputs illustrates why average latency or token throughput alone is insufficient for evaluating SLMs in legal RAG.

\section{Discussion}\label{sec:discussion}

The study's main finding is that inference speed and readable output do not necessarily imply citation-grounded responses. Qwen2.5-1.5B-Instruct produced structurally usable outputs for all 50 queries, but only a small proportion of those outputs contained at least one citation identifier from the retrieved set. In contrast, Phi-3 Mini and Llama-3.2-1B had higher citation-grounded response rates, but their outputs still require substantive assessment before any claim can be made about legal reliability.

This result has practical implications for legal RAG systems. A system intended to assist legal research should not select a generator solely on the basis of latency or general-purpose benchmark performance. It should also measure whether the generator follows evidence constraints imposed by retrieval. The observed differences among models show that structural usability and citation behaviour should be evaluated separately.

Citation precision and citation-grounded response rate are useful diagnostics because they can be computed by comparing generated identifiers with the retrieved evidence set. However, neither measure is sufficient to establish answer quality. A response may cite only retrieved cases while misinterpreting them, omitting a controlling precedent, or reaching an unsupported legal conclusion. This distinction is consistent with research that separates citation correctness from genuine citation faithfulness \cite{wallat2025faithfulness}. Legal-domain studies likewise caution that fluent legal text can contain fabricated or unsupported propositions \cite{dahl2024legal}.

The results suggest that model choice for local legal RAG should be based on a multi-dimensional evaluation. Latency, memory use, structural reliability, citation behaviour, and robustness to long retrieved contexts can vary independently. In addition, the current measurements are specific to one hardware and software configuration; the exact CPU, GPU, RAM, operating system, and \texttt{llama-cpp-python} version have been reported in Table~\ref{table:specs}.

\begin{table}[t]
    \centering
    \caption{Hardware and software configuration of the local evaluation machine.}
    \label{table:specs}
    \small\setlength{\tabcolsep}{3pt}
    \renewcommand{\arraystretch}{1.12}
    \begin{tabularx}{\columnwidth}{@{}>{\raggedright\arraybackslash}XX@{}}
    \toprule
    Attribute & Details\\
    \midrule
    Exact CPU model	& \texttt{13th Gen Intel(R) Core(TM) i7-1360P}\\
    \\
    GPU model / VRAM & Not Used\\
    System RAM	& 15.69 GB detected (16 GB approx.)\\
    Operating system and version & Windows 10 Home\\ 
    Python version and package versions & 	Python 3.13.5\\
    \texttt{llama-cpp-python} version & \texttt{0.3.36}\\
    \bottomrule
    \end{tabularx}
\end{table}

For deployment in privacy-sensitive environments, local execution can reduce the need to transmit documents and queries to an external model service, but it does not by itself ensure that generated legal content is reliable or that the complete application has no data-egress pathway. A local system should therefore include retrieval transparency, citation validation, uncertainty communication, and human review before any output is used in legal decision-making.

\section{Limitations}\label{sec:limitations}

This study has several limitations.

\begin{itemize}
    \item The evaluation measures structural usability and citation behaviour, not factual or legal correctness. No claim is made that structurally usable or citation-grounded responses are legally accurate.
    \item Citation matching is based on whether cited case identifiers appear in the retrieved set. It does not verify whether a cited case is relevant or correctly interpreted.
    \item The prompt and generation settings were held fixed across models. This supports comparability but may disadvantage models with different preferred instruction formats or context-handling behaviour.
    \item The maximum output length was 160 new tokens. This causes output-budget saturation in a substantial proportion of responses and may affect structural or citation outcomes.
    \item The evaluation uses a single hardware and software configuration. Results may differ across CPUs, operating systems, llama.cpp versions, and quantization formats.
    \item All 50 AILA queries were included in the generation experiment, rather than using only the benchmark's 40-query test split. The reported generation figures should therefore not be interpreted as official test-split results.
   
\end{itemize}

\section{Future Work}\label{sec:future-work}

Future work should extend the evaluation in four directions.

First, retrieval quality should be evaluated independently using the AILA relevance judgments, including mean average precision (MAP), precision at \(k\), and reciprocal rank measures. These are established measures for evaluating ranked retrieval systems \cite{manning2008ir}. This would help separate retrieval failures from generator failures.

Second, citation matching should be complemented by human evaluation of legal relevance, factual support, reasoning quality, and potentially misleading statements. Automated citation checks can identify references absent from the retrieved context but cannot determine whether a response is legally sound.

Third, the study should test sensitivity to retrieval depth, excerpt length, prompt format, output budget, and decoding parameters. A factorial design would help identify whether citation failures arise primarily from retrieval, prompt construction, context truncation, or generation behaviour.

Fourth, a privacy-preserving preprocessing layer could be evaluated as a separate controlled condition. Such a layer should mask sensitive entities before prompt assembly while preserving legal facts, case identifiers, statutes, and dates needed for retrieval and reasoning. Its effectiveness should be measured using manually annotated evaluation data, not merely the number of redactions performed.

\section{Conclusion}\label{sec:conclusion}

This study presents a local legal RAG benchmark for five small language models. By holding BM25 retrieval fixed and evaluating structural usability, citation behaviour, and inference efficiency, the study shows that these dimensions can diverge substantially across models.

The results indicate that fast, structurally usable generation does not necessarily produce responses that cite the retrieved evidence. Qwen2.5-1.5B-Instruct achieved the highest structural usability rate, while Phi-3 Mini had the highest citation-grounded response rate and Llama-3.2-1B showed the strongest observed inference efficiency. These findings emphasize the need to evaluate legal RAG systems using task-specific constraints rather than fluency or speed alone. Citation matching should be treated as an initial diagnostic, not as evidence of legal correctness or claim-level faithfulness.

Future work should extend the protocol with independent retrieval-quality evaluation, human assessment of legal reasoning, sensitivity analysis, and a separately evaluated privacy-preserving preprocessing layer.

\backmatter
\section*{Declarations}

\subsection*{Funding}
No funding was received for conducting this study.

\subsection*{Conflict of interest}
The authors have no relevant financial or non-financial interests to disclose.

\subsection*{Ethics approval and consent to participate}

Not applicable. This study used publicly available
FIRE 2019 AILA benchmark data and did not involve
the recruitment or participation of human subjects.

\subsection*{Consent for publication}
Not applicable.

\subsection*{Author contributions}

Bhavya Yajush Awasthi contributed to the conceptualization of the study, methodology, experimental design, implementation, analysis, and manuscript preparation. Amit Khaparde contributed to the project supervision, guidance, literature review, result analysis and manuscript review.

\subsection*{Data availability}
The FIRE 2019 AILA dataset is publicly available through its official benchmark release. More information is available at \url{https://www.kaggle.com/datasets/ananyapam7/legalai}.

\subsection*{Code availability}
The implementation and evaluation code are available at GitHub Repo \url{https://github.com/Baddynicki/implementation}.

\bibliography{references}

\end{document}